\documentclass{article}

\PassOptionsToPackage{numbers,compress}{natbib}
\usepackage[dblblindworkshop,final]{neurips_2026}
\workshoptitle{From Pretrained Representations to Acting Agents}

\usepackage[utf8]{inputenc}
\usepackage[T1]{fontenc}
\usepackage{amsmath,amssymb}
\usepackage{booktabs}
\usepackage{array}
\usepackage{arydshln}
\usepackage{float}
\usepackage{placeins}
\usepackage{needspace}
\usepackage{graphicx}
\usepackage{microtype}
\usepackage{xcolor}
\usepackage{url}
\usepackage{hyperref}

\newcommand{\curpred}[2]{#1\,/\,#2}

\title{Tunnel Room: Probing What JEPA World Models Preserve}

\author{
  Yash Dagade\thanks{Work done while Member of Technical Staff at Pantheon.} \\
  Pantheon \\
  \texttt{yash.dagade@duke.edu}
  \And
  Taj Gillin \\
  Brown University \\
  \texttt{taj\_gillin@brown.edu}
}

\begin{document}
\maketitle

\begin{abstract}
Joint-Embedding Predictive Architectures (JEPAs) learn representations that
abstract away visual details unnecessary for prediction, but which information
is preserved or discarded remains poorly understood. We introduce
\emph{Tunnel Room}, a controlled navigation benchmark that probes this question
by making a small visual cue, such as color or shape, determine where a tunnel
leads. We study LeWorldModel (LeWM) and find a consistent separation between
learning \emph{where tunnels are} and \emph{where they lead}. On Tunnel Room
Color, linear probes recover tunnel locations with mean $R^2=.934$, but achieve
only $.224$ when the same coordinates are identified by color. Reconstructions and goal-energy
landscapes similarly preserve tunnel geometry. The effect extends to prediction and planning, where planners favor the nearest
tunnel even when it is incorrect, and cue swaps that lead to different
destinations produce substantially less separation in predicted than observed
features. These results highlight a challenge for JEPA-based world models:
information that is visually small may nevertheless be critical for predicting
the consequences of actions. Why models develop this particular representational
asymmetry remains an open question.
\end{abstract}

\section{Introduction}
\label{sec:introduction}

Joint-Embedding Predictive Architectures (JEPAs) have emerged as a promising approach to world modelling and visual representation learning
\citep{assran2023ijepa,bardes2024vjepa,assran2025vjepa2,murlabadia2026vjepa21,maes2026stableworldmodel}.
By predicting in latent space rather than pixel space, JEPAs can abstract away visual details that are unnecessary for the predictive objective
\citep{lecun2022path,balestriero2025lejepa}.
Such representations can support planning through learned latent dynamics
\citep{sobal2025latentplanning,maes2026leworldmodel}. However, a detail that contributes little to the prediction loss may still determine the correct action. Appendix~\ref{app:related} discusses this question in relation to prior work.

We introduce \emph{Tunnel Room}, a controlled navigation benchmark for testing whether such decision-critical cues remain useful to a world model. Tunnel colors or shapes determine which destinations are connected, while tunnel locations determine only where entrances are found. Because the nearest entrance may lead to the wrong destination, the task separates knowing \emph{where a tunnel is} from knowing \emph{where it leads}.

Our contributions are twofold. (1) We introduce \emph{Tunnel Room} and its Color, Shape, and Palette variants (Section~\ref{sec:benchmark}). (2) We show that LeWM represents tunnel locations more reliably than the cues that determine their destinations, tracing this gap across probes, reconstructions, energy landscapes, predicted transitions, and planning (Section~\ref{sec:results}). We investigate a possible explanation through transition exposure (Appendix~\ref{app:exposure}), but leave the mechanism as an open question. Project page and code: \url{https://yashdagade.github.io/jepa_features/} and \mbox{\url{https://github.com/YashDagade/jepa_features}}.

\section{Tunnel Room}
\label{sec:benchmark}

\begin{figure}[t]
  \centering
  \includegraphics[width=\linewidth]{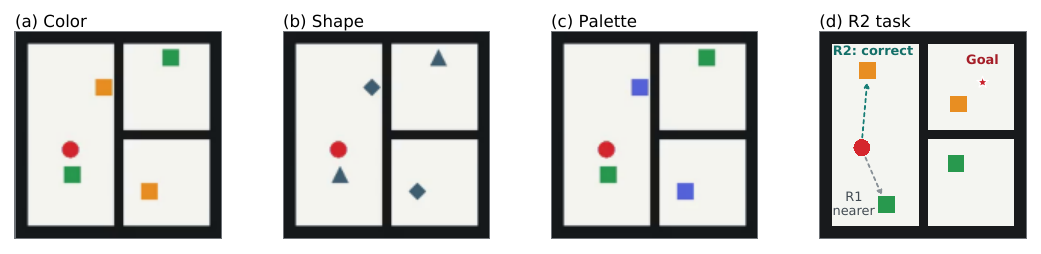}
  \caption{\textbf{Tunnel Room requires cue-guided navigation.}
  (a--c) Color, Shape, and Palette share the same geometry but use different
  visual cues to identify paired tunnel endpoints; the red dot denotes the
  agent. (d) A rank 2 (R2) task, where the tunnel leading to the goal is farther from
  the agent than the incorrect tunnel.}
  \label{fig:taskrank}
\end{figure}

Tunnel Room consists of a central \emph{hub} and two \emph{leaf} rooms connected by paired tunnels (Figure~\ref{fig:taskrank}). An agent begins in the hub and must reach a goal in one of the leaves. Entering a tunnel teleports the agent to its matching endpoint, with the pairing determined by a visible cue. Because tunnel positions and cue assignments vary across episodes, entrance location alone does not determine the correct route: the agent must associate each cue with the destination it reaches.

We construct three variants that preserve the same navigation problem while changing the visual cue: \emph{Color} uses green/orange tunnels, \emph{Shape} uses triangles/diamonds, and \emph{Palette} uses green/blue. We refer to the association between a tunnel's visual cue and its paired destination as the \emph{cue-binding}. We focus on Color in the main text and report Shape and Palette results in Appendix~\ref{app:variants}. All three variants show the same qualitative pattern: locations are easier to recover than cue-indexed endpoints.

We train LeWM \citep{maes2026leworldmodel} on 10,000 expert trajectories to predict future latent states from observation and action histories. Our primary configuration adds an inverse-dynamics (IDM) auxiliary objective \citep{ivashkov2026sensorimotor} and replaces the native CLS readout with a learned spatial $8\times8$ aggregation inspired by \citet{wang2026temporal}. These modifications substantially improve localization and planning relative to the native configuration; Appendices~\ref{app:ablations} and \ref{app:aggregator} explain the two modifications and test their removal, including CLS replications across all three variants. Appendix~\ref{app:protocols} describes trajectory collection and evaluation.

\section{LeWM learns locations more reliably than cues}
\label{sec:results}

We first ask what information about the tunnels is recoverable from LeWM's
frozen representations. We fit linear and MLP probes to predict the same
tunnel coordinates under two labelings: \emph{location} probes identify
endpoints by their top/bottom position, whereas \emph{cue} probes identify
them by color. We report
mean absolute error (MAE) in pixels and $R^2$;
Figure~\ref{fig:mae} illustrates these error magnitudes at the task scale.

\begin{table}[!htbp]
\centering
\caption{\textbf{Tunnel location is substantially more recoverable than cue
identity.} Entries report linear/MLP MAE (pixels) and $R^2$, averaged over
$x/y$ coordinates. Top/bottom index tunnels by spatial position, whereas
Green/Orange index the same tunnels by cue identity. MLP results average
three fits; see Appendix~\ref{app:probes} for details.}
\label{tab:probes}
\renewcommand{\arraystretch}{1.10}
\setlength{\tabcolsep}{3pt}
\begin{tabular*}{\linewidth}{@{\extracolsep{\fill}}lrrrr@{}}
\toprule
 & \multicolumn{2}{c}{Central room} & \multicolumn{2}{c}{Destination rooms} \\
\cmidrule(lr){2-3}\cmidrule(l){4-5}
Endpoint & MAE $\downarrow$ & $R^2\uparrow$ & MAE $\downarrow$ & $R^2\uparrow$ \\
\midrule
Top & \curpred{4.63}{6.14} & \curpred{.919}{.851} & \curpred{2.72}{3.82} & \curpred{.960}{.925} \\
Bottom & \curpred{5.14}{6.34} & \curpred{.900}{.844} & \curpred{2.82}{4.06} & \curpred{.958}{.919} \\
\noalign{\vskip 2pt}
\cdashline{1-5}[.5pt/2pt]
\noalign{\vskip 2pt}
Green & \curpred{25.05}{25.43} & \curpred{.256}{.275} & \curpred{29.81}{29.47} & \curpred{.180}{.257} \\
Orange & \curpred{25.01}{25.40} & \curpred{.289}{.318} & \curpred{29.72}{29.72} & \curpred{.172}{.240} \\
\bottomrule
\end{tabular*}
\end{table}

Linear probes recover tunnel locations with a mean MAE of
$3.83$ pixels and $R^2=.934$, compared with $27.40$ pixels and $R^2=.224$
when the same coordinates must be identified by color
(Table~\ref{tab:probes}). Increasing probe capacity does not have a meaningful effect, and
MLP probes achieve mean $R^2=.885$ for location and only $.273$ for cue
identity. LeWM therefore represents \emph{where} tunnels are far more
reliably than \emph{which} tunnel is green or orange. Shape and Palette show the same gap (Appendix~\ref{app:variants}); Appendix~\ref{app:probes} illustrates the coordinate-error scale.

\begin{figure}[t]
  \centering
  \includegraphics[width=.948\linewidth]{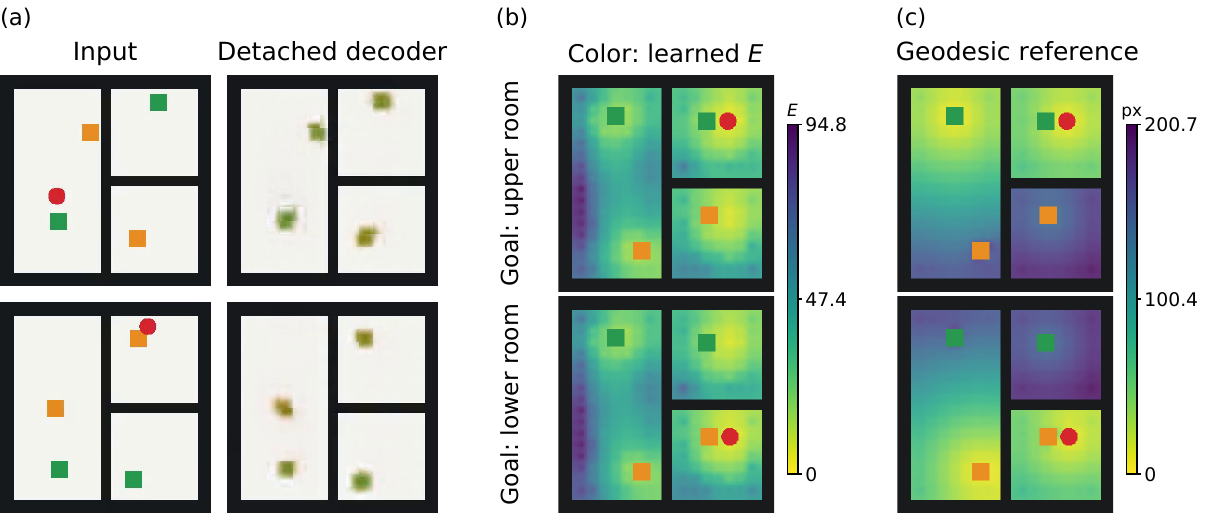}
  \caption{\textbf{LeWM preserves tunnel geometry but weakens cue binding.}
  (a) Two Color inputs and their detached-decoder reconstructions, shown
  side by side. Shape and Palette variations can be seen in Appendix~\ref{app:variants}.
  (b) Learned goal energy $E$ and (c) geodesic reference energy.
  Rows switch the goal between leaf rooms (red dots). Yellow denotes low
  energy; each map column shares a scale across goals.}
  \label{fig:decoders}
  \label{fig:similarity}
\end{figure}

We next ask whether this asymmetry is visible directly in the information
retained by the representation. We train a detached decoder to reconstruct
observations from LeWM features. Reconstructions preserve the room geometry and tunnel
locations, but the green and orange markers are poorly separated and tend
towards the mean of the two colors. (Figure~\ref{fig:decoders}a).
This further supports the probe result: spatial structure
is readily recoverable, while tunnel cue identity is substantially weakened.

\subsection{Planning favors the nearest tunnel}

The representation results suggest that planning may be biased toward the
nearest tunnel regardless of which tunnel leads to the goal. We test this
with \emph{rank-based planning}: in R1 episodes, the correct tunnel is nearest
to the agent, whereas in R2 episodes it is farther away
(Figure~\ref{fig:taskrank}d). A nearest-tunnel strategy therefore succeeds on
R1 but fails on R2.

\begin{table}[H]
\noindent
\begin{minipage}[t]{.35\linewidth}
\vspace{0pt}
\raggedright
Planning success is strongly rank-dependent. CEM falls from $80\%$ on R1 to
$16\%$ on R2, while GD falls from $64\%$ to $52\%$. More directly, on R2
episodes CEM enters the nearer, incorrect tunnel first in $88\%$ of Color
cases; GD does so in $52\%$. This supports a proximity bias, particularly
for CEM. Appendix~\ref{app:planning} gives the full breakdown and protocol.
\end{minipage}\hfill
\begin{minipage}[t]{.61\linewidth}
\vspace{0pt}
\centering
\caption{\textbf{Planning success depends more on tunnel rank than cue.}
Entries report success (\%) for cross-entropy method/gradient descent (CEM/GD). R1/R2 contain 25 cases each; Green/Orange contain 16/34 cases pooled across ranks.}
\label{tab:rankplanning}
\renewcommand{\arraystretch}{1.30}
\setlength{\tabcolsep}{0pt}
\begin{tabular}{@{}*{4}{>{\centering\arraybackslash}p{.25\linewidth}}@{}}
\toprule
\multicolumn{2}{c}{Rank-based success $\uparrow$} &
\multicolumn{2}{c}{Cue-based success $\uparrow$} \\
\cmidrule(lr){1-2}\cmidrule(lr){3-4}
R1 & R2 & Green & Orange \\
\midrule
\curpred{80.0}{64.0} & \curpred{16.0}{52.0} &
\curpred{56.3}{62.5} & \curpred{44.1}{55.9} \\
\bottomrule
\end{tabular}
\end{minipage}
\end{table}

\subsection{Energy landscapes}

We measure how close each observed state is to a goal image in LeWM's
representation space by taking the squared difference between latents, defining the goal energy $E$, where lower values mean the states are closer. For comparison, the geodesic
reference uses the shortest remaining walking distance through the true
paired tunnels as its energy. As expected, its low-energy route changes when the goal
moves to the other leaf room (Figure~\ref{fig:similarity}c). LeWM instead
assigns low energy near multiple tunnel endpoints for both goals
(Figure~\ref{fig:similarity}b). This further supports the probe and decoder results:
the representation distinguishes tunnel locations more clearly than their
destinations. Appendix~\ref{app:landscapes} describes how the maps are computed.

\subsection{Cue swaps reveal weak destination prediction}

\begin{figure}[!htbp]
  \centering
  \includegraphics[width=\linewidth]{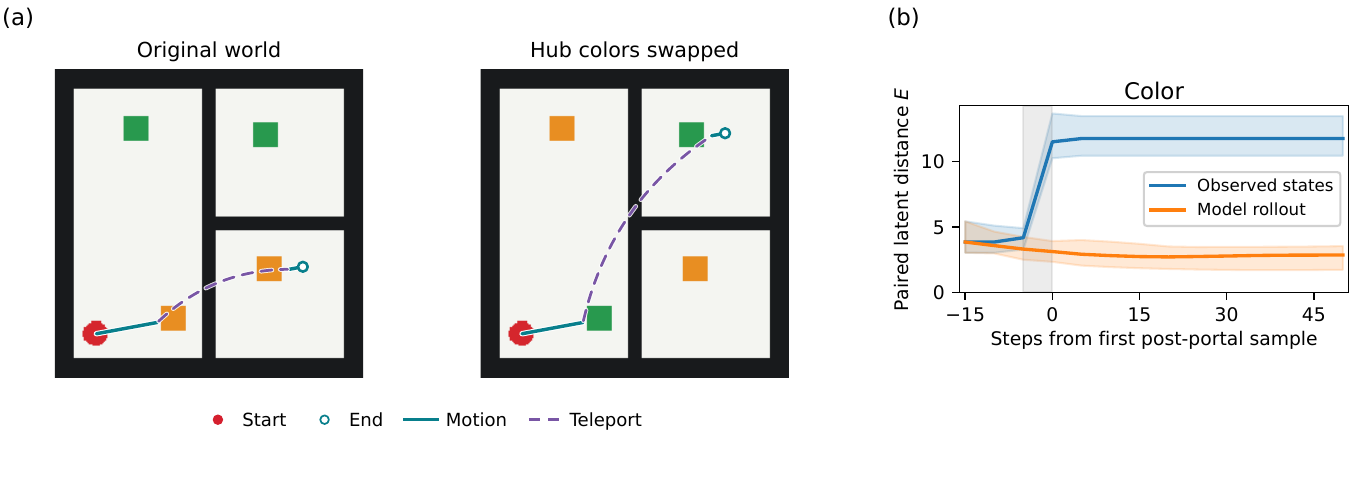}
  \caption{\textbf{Predicted features separate too little after a cue swap.}
  (a) Paired worlds differ only in the assignment of hub colors; identical
  actions therefore lead to different leaf rooms after teleportation. 
  (b) Paired latent distance between the two worlds for encoded observations
  (blue) and LeWM rollouts (orange), showing medians and interquartile ranges
  over 16 geometries. The gray interval contains the tunnel crossing.}
  \label{fig:color-swap}
\end{figure}

We next test whether LeWM uses tunnel cues to predict their downstream
consequences. For each geometry, we construct a paired world by swapping the
two hub colors while holding tunnel locations and leaf colors fixed
(Figure~\ref{fig:color-swap}a). We execute the same action sequence in both
worlds. The resulting trajectories are identical before entering the tunnel,
but the swapped pairing sends the agents to different leaf rooms after
teleportation. LeWM is conditioned only on observations before the crossing
and must predict the subsequent trajectories without receiving additional
observations.

After teleportation, observed representations
diverge sharply, while predicted representations remain comparatively close
(Figure~\ref{fig:color-swap}b). Thus, although
LeWM detects the visual cue change, its predictions weakly reflect the
different destinations implied by that change. General prediction error may
also contribute to this gap. See Appendix~\ref{app:portal-swap} for further details.

\section{Conclusion}

Tunnel Room exposes a gap between learning \emph{where} relevant structures
are and learning \emph{what they imply} for future states. Across probes,
reconstructions, energy landscapes, cue swaps, and planning behavior, LeWM
represents tunnel geometry substantially more reliably than the cue binding
that determines where each tunnel leads. The model is not simply insensitive
to the cues, as swapping tunnel colors changes its representation, but this
difference is weakly propagated to predicted destinations, and planning
remains strongly biased toward the nearest tunnel.

Why this gap emerges remains open. Limited exposure to cue-dependent
transitions is one possible explanation. Increasing that exposure changes
decoder appearance but does not consistently improve cue MAE or $R^2$
(Appendix~\ref{app:exposure}). This matters more broadly for JEPA-based world
models, as successful abstraction requires discarding irrelevant visual detail
without losing information that determines the consequences of an action.
Understanding how predictive representations make this distinction, and how
to ensure that decision-critical cues are preserved, remains an important
direction for future work.

\clearpage

\begin{ack}
This work was done while Yash Dagade was a Member of Technical Staff at Pantheon.
We would like to thank the entire Pantheon research team for the resources and guidance that supported this project.
\end{ack}

\begingroup
\small
\bibliographystyle{abbrvnat}
\bibliography{references}

\begin{thebibliography}{23}
\providecommand{\natexlab}[1]{#1}
\providecommand{\url}[1]{\texttt{#1}}
\expandafter\ifx\csname urlstyle\endcsname\relax
  \providecommand{\doi}[1]{doi: #1}\else
  \providecommand{\doi}{doi: \begingroup \urlstyle{rm}\Url}\fi

\bibitem[Assran et~al.(2023)Assran, Duval, Misra, Bojanowski, Vincent, Rabbat,
  LeCun, and Ballas]{assran2023ijepa}
M.~Assran, Q.~Duval, I.~Misra, P.~Bojanowski, P.~Vincent, M.~Rabbat, Y.~LeCun,
  and N.~Ballas.
\newblock Self-supervised learning from images with a joint-embedding
  predictive architecture.
\newblock In \emph{IEEE/CVF Conference on Computer Vision and Pattern
  Recognition}, pages 15619--15629, 2023.
\newblock \doi{10.1109/CVPR52729.2023.01499}.

\bibitem[Assran et~al.(2025)Assran, Bardes, Fan, Garrido, Howes, Komeili,
  Muckley, Rizvi, Roberts, Sinha, Zholus, Arnaud, Gejji, Martin, Hogan, Dugas,
  Bojanowski, Khalidov, Labatut, Massa, Szafraniec, Krishnakumar, Li, Ma,
  Chandar, Meier, LeCun, Rabbat, and Ballas]{assran2025vjepa2}
M.~Assran, A.~Bardes, D.~Fan, Q.~Garrido, R.~Howes, M.~Komeili, M.~Muckley,
  A.~Rizvi, C.~Roberts, K.~Sinha, A.~Zholus, S.~Arnaud, A.~Gejji, A.~Martin,
  F.~R. Hogan, D.~Dugas, P.~Bojanowski, V.~Khalidov, P.~Labatut, F.~Massa,
  M.~Szafraniec, K.~Krishnakumar, Y.~Li, X.~Ma, S.~Chandar, F.~Meier, Y.~LeCun,
  M.~Rabbat, and N.~Ballas.
\newblock {V-JEPA 2}: Self-supervised video models enable understanding,
  prediction and planning, 2025.
\newblock URL \url{https://arxiv.org/abs/2506.09985}.

\bibitem[Balestriero and LeCun(2025)]{balestriero2025lejepa}
R.~Balestriero and Y.~LeCun.
\newblock {LeJEPA}: Provable and scalable self-supervised learning without the
  heuristics.
\newblock \emph{arXiv preprint arXiv:2511.08544}, 2025.

\bibitem[Bardes et~al.(2022)Bardes, Ponce, and LeCun]{bardes2022vicreg}
A.~Bardes, J.~Ponce, and Y.~LeCun.
\newblock {VICReg}: Variance-invariance-covariance regularization for
  self-supervised learning.
\newblock In \emph{International Conference on Learning Representations}, 2022.

\bibitem[Bardes et~al.(2024)Bardes, Garrido, Ponce, Chen, Rabbat, LeCun,
  Assran, and Ballas]{bardes2024vjepa}
A.~Bardes, Q.~Garrido, J.~Ponce, X.~Chen, M.~G. Rabbat, Y.~LeCun, M.~Assran,
  and N.~Ballas.
\newblock Revisiting feature prediction for learning visual representations
  from video.
\newblock \emph{Transactions on Machine Learning Research}, 2024.

\bibitem[Destrade et~al.(2025)Destrade, Bounou, Le~Lidec, Ponce, and
  LeCun]{destrade2025value}
M.~Destrade, O.~Bounou, Q.~Le~Lidec, J.~Ponce, and Y.~LeCun.
\newblock Value-guided action planning with {JEPA} world models.
\newblock \emph{arXiv preprint arXiv:2601.00844}, 2025.
\newblock URL \url{https://arxiv.org/abs/2601.00844}.

\bibitem[Garrido et~al.(2024)Garrido, Assran, Ballas, Bardes, Najman, and
  LeCun]{garrido2024iwm}
Q.~Garrido, M.~Assran, N.~Ballas, A.~Bardes, L.~Najman, and Y.~LeCun.
\newblock Learning and leveraging world models in visual representation
  learning.
\newblock \emph{arXiv preprint arXiv:2403.00504}, 2024.
\newblock URL \url{https://arxiv.org/abs/2403.00504}.

\bibitem[Ivashkov et~al.(2026)Ivashkov, Balestriero, and
  Sch{\"o}lkopf]{ivashkov2026sensorimotor}
P.~Ivashkov, R.~Balestriero, and B.~Sch{\"o}lkopf.
\newblock Sensorimotor world models: Perception for action via inverse
  dynamics.
\newblock \emph{arXiv preprint arXiv:2606.20104}, 2026.
\newblock \doi{10.48550/arXiv.2606.20104}.

\bibitem[Klindt et~al.(2026)Klindt, LeCun, and Balestriero]{klindt2026when}
D.~Klindt, Y.~LeCun, and R.~Balestriero.
\newblock When does {LeJEPA} learn a world model?, 2026.
\newblock URL \url{https://arxiv.org/abs/2605.26379}.

\bibitem[Kuang et~al.(2026{\natexlab{a}})Kuang, Dagade, Chakraborty,
  Learned-Miller, Balestriero, Rudner, and LeCun]{kuang2026radialvcreg}
Y.~Kuang, Y.~Dagade, D.~Chakraborty, E.~Learned-Miller, R.~Balestriero,
  T.~G.~J. Rudner, and Y.~LeCun.
\newblock {Radial-VCReg}: More informative representation learning through
  radial gaussianization, 2026{\natexlab{a}}.
\newblock URL \url{https://arxiv.org/abs/2602.14272}.

\bibitem[Kuang et~al.(2026{\natexlab{b}})Kuang, Dagade, Rudner, Balestriero,
  and LeCun]{kuang2026rectified}
Y.~Kuang, Y.~Dagade, T.~G.~J. Rudner, R.~Balestriero, and Y.~LeCun.
\newblock Rectified {LpJEPA}: Joint-embedding predictive architectures with
  sparse and maximum-entropy representations.
\newblock \emph{arXiv preprint arXiv:2602.01456}, 2026{\natexlab{b}}.
\newblock \doi{10.48550/arXiv.2602.01456}.

\bibitem[LeCun(2022)]{lecun2022path}
Y.~LeCun.
\newblock A path towards autonomous machine intelligence.
\newblock \emph{OpenReview preprint}, 2022.
\newblock URL \url{https://openreview.net/forum?id=BZ5a1r-kVsf}.

\bibitem[Littwin et~al.(2024)Littwin, Saremi, Advani, Thilak, Nakkiran, Huang,
  and Susskind]{littwin2024jepa}
E.~Littwin, O.~Saremi, M.~Advani, V.~Thilak, P.~Nakkiran, C.~Huang, and
  J.~Susskind.
\newblock How {JEPA} avoids noisy features: The implicit bias of deep linear
  self distillation networks, 2024.
\newblock URL \url{https://arxiv.org/abs/2407.03475}.

\bibitem[Maes et~al.(2026{\natexlab{a}})Maes, Le~Lidec, Facury, Massaudi,
  Chaurasia, Capuano, Gao, Gillin, Haramati, Scieur, LeCun, and
  Balestriero]{maes2026stableworldmodel}
L.~Maes, Q.~Le~Lidec, L.~Facury, N.~Massaudi, A.~Chaurasia, F.~Capuano, R.~Gao,
  T.~Gillin, D.~Haramati, D.~Scieur, Y.~LeCun, and R.~Balestriero.
\newblock {stable-worldmodel}: A platform for reproducible world modeling
  research and evaluation, 2026{\natexlab{a}}.
\newblock URL \url{https://arxiv.org/abs/2605.21800}.

\bibitem[Maes et~al.(2026{\natexlab{b}})Maes, Le~Lidec, Scieur, LeCun, and
  Balestriero]{maes2026leworldmodel}
L.~Maes, Q.~Le~Lidec, D.~Scieur, Y.~LeCun, and R.~Balestriero.
\newblock {LeWorldModel}: Stable end-to-end joint-embedding predictive
  architecture from pixels.
\newblock \emph{arXiv preprint arXiv:2603.19312}, 2026{\natexlab{b}}.
\newblock \doi{10.48550/arXiv.2603.19312}.

\bibitem[Mur-Labadia et~al.(2026)Mur-Labadia, Muckley, Bar, Assran, Sinha,
  Rabbat, LeCun, Ballas, and Bardes]{murlabadia2026vjepa21}
L.~Mur-Labadia, M.~Muckley, A.~Bar, M.~Assran, K.~Sinha, M.~Rabbat, Y.~LeCun,
  N.~Ballas, and A.~Bardes.
\newblock {V-JEPA 2.1}: Unlocking dense features in video self-supervised
  learning.
\newblock \emph{arXiv preprint arXiv:2603.14482}, 2026.
\newblock URL \url{https://arxiv.org/abs/2603.14482}.

\bibitem[Oquab et~al.(2024)Oquab, Darcet, Moutakanni, Vo, Szafraniec, Khalidov,
  Fernandez, Haziza, Massa, El-Nouby, Assran, Ballas, Galuba, Howes, Huang, Li,
  Misra, Rabbat, Sharma, Synnaeve, Xu, Jegou, Mairal, Labatut, Joulin, and
  Bojanowski]{oquab2023dinov2}
M.~Oquab, T.~Darcet, T.~Moutakanni, H.~V. Vo, M.~Szafraniec, V.~Khalidov,
  P.~Fernandez, D.~Haziza, F.~Massa, A.~El-Nouby, M.~Assran, N.~Ballas,
  W.~Galuba, R.~Howes, P.-Y. Huang, S.-W. Li, I.~Misra, M.~Rabbat, V.~Sharma,
  G.~Synnaeve, H.~Xu, H.~Jegou, J.~Mairal, P.~Labatut, A.~Joulin, and
  P.~Bojanowski.
\newblock {DINOv2}: Learning robust visual features without supervision.
\newblock \emph{Transactions on Machine Learning Research}, 2024.

\bibitem[Sobal et~al.(2025)Sobal, Zhang, Cho, Balestriero, Rudner, and
  LeCun]{sobal2025latentplanning}
U.~Sobal, W.~Zhang, K.~Cho, R.~Balestriero, T.~G.~J. Rudner, and Y.~LeCun.
\newblock Learning from reward-free offline data: A case for planning with
  latent dynamics models.
\newblock In \emph{Advances in Neural Information Processing Systems},
  volume~38, pages 43905--43941, 2025.
\newblock \doi{10.52202/085713-1465}.

\bibitem[Sobal et~al.(2022)Sobal, S~V, Jalagam, Carion, Cho, and
  LeCun]{sobal2022slow}
V.~Sobal, J.~S~V, S.~Jalagam, N.~Carion, K.~Cho, and Y.~LeCun.
\newblock Joint embedding predictive architectures focus on slow features.
\newblock \emph{NeurIPS Workshop on Self-Supervised Learning---Theory and
  Practice}, 2022.

\bibitem[Wang et~al.(2026)Wang, Bounou, Zhou, Balestriero, Rudner, LeCun, and
  Ren]{wang2026temporal}
Y.~Wang, O.~Bounou, G.~Zhou, R.~Balestriero, T.~G.~J. Rudner, Y.~LeCun, and
  M.~Ren.
\newblock Temporal straightening for latent planning.
\newblock In \emph{International Conference on Machine Learning}, 2026.
\newblock URL \url{https://arxiv.org/abs/2603.12231}.

\bibitem[Yan et~al.(2026)Yan, Zhu, Jia, Yin, He, Zhong, Li, Lu, Li, Zhang,
  Chen, Song, Chen, Gao, and Li]{yan2026psgjepa}
H.~Yan, J.~Zhu, M.~Jia, R.~Yin, J.~He, Z.~Zhong, J.~Li, J.~Lu, H.~Li, T.~Zhang,
  J.~Chen, W.~Song, W.~Chen, Y.~Gao, and H.~Li.
\newblock Is forward prediction enough? physical state grounding for {JEPA}
  world models.
\newblock \emph{arXiv preprint arXiv:2608.06799}, 2026.
\newblock URL \url{https://arxiv.org/abs/2608.06799}.

\bibitem[Yu et~al.(2025)Yu, Chen, Liu, Horiuchi, Braverman, Xu, Haramati, and
  Balestriero]{yu2025auxjepa}
J.~Yu, S.~Chen, M.~Liu, N.~Horiuchi, V.~Braverman, Z.~Xu, D.~Haramati, and
  R.~Balestriero.
\newblock Why and how auxiliary tasks improve {JEPA} representations, 2025.
\newblock URL \url{https://arxiv.org/abs/2509.12249}.

\bibitem[Zhou et~al.(2025)Zhou, Pan, LeCun, and Pinto]{zhou2025dinowm}
G.~Zhou, H.~Pan, Y.~LeCun, and L.~Pinto.
\newblock {DINO-WM}: World models on pre-trained visual features enable
  zero-shot planning.
\newblock In \emph{International Conference on Machine Learning}, volume 267 of
  \emph{Proceedings of Machine Learning Research}, pages 79115--79135, 2025.

\end{thebibliography}
\endgroup

\appendix

\section{Shape and Palette comparisons}
\label{app:variants}

The main paper focuses on Color version of the dataset; however we repeat the same experiments with Shape
(triangles/diamonds) and Palette (green/blue) and observe a similar trend: tunnel locations are easier to recover than cue identity, and planning performs worse when the correct tunnel is farther away. 

\begin{figure}[!htbp]
  \centering
  \includegraphics[width=\linewidth]{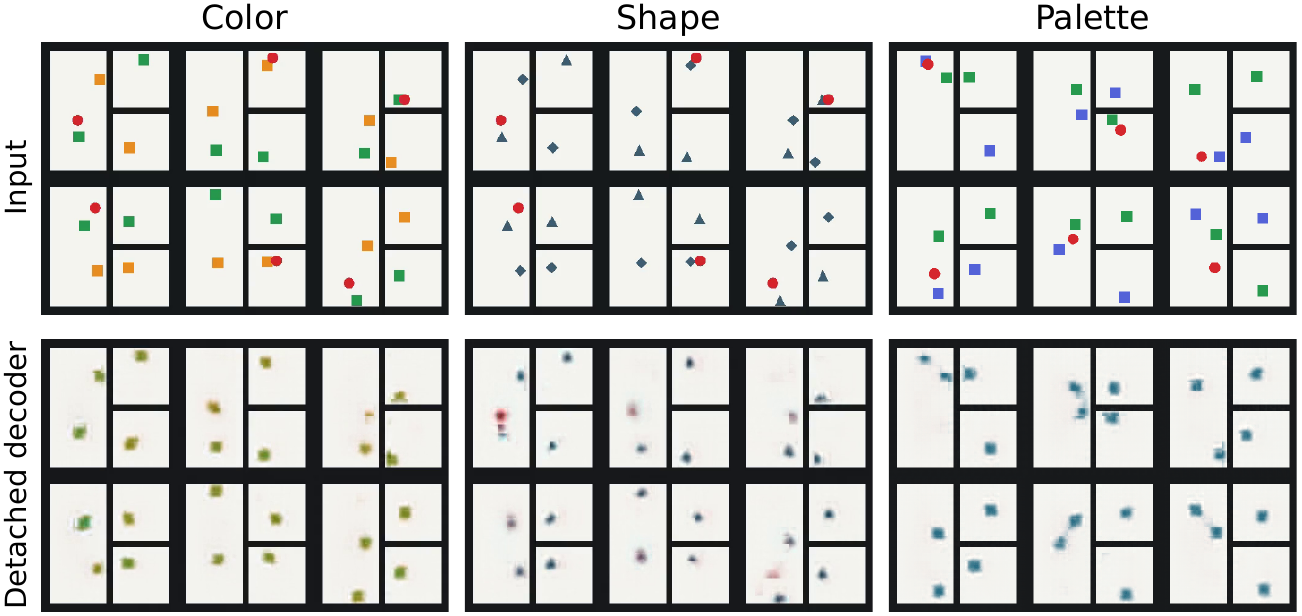}
  \caption{\textbf{Reconstructions preserve the rooms but weaken their cues.}
  Original observations (top) and decoded images (bottom) for Color, Shape,
  and Palette. All six recorded clips per variant are shown. Snapshot
  timing and the decoder protocol are given in
  Appendix~\ref{app:planning}.}
  \label{fig:variant-decoders}
\end{figure}

\begin{figure}[!htbp]
  \centering
  \includegraphics[width=\linewidth]{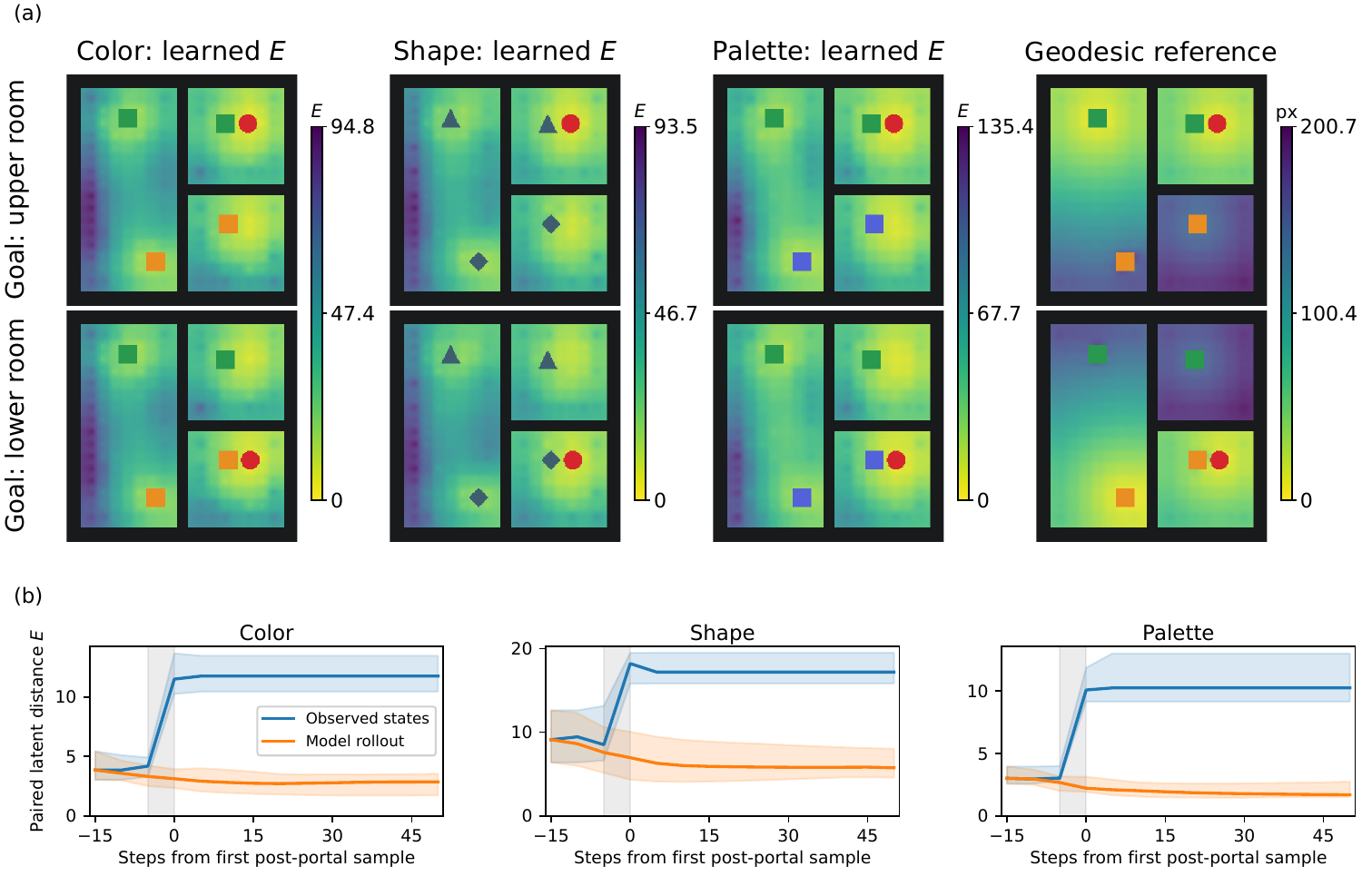}
  \caption{\textbf{Weak route distinctions persist across cue variants.}
  (a) Goal-energy landscapes for Color, Shape, and Palette, compared with
  geodesic distance under the true tunnel pairings. Rows switch the goal room;
  yellow denotes lower energy or distance and red disks mark goals. Across
  variants, LeWM assigns low energy near multiple tunnel endpoints rather than
  selectively favoring the tunnel paired with the goal.
  (b) Cue-swap experiments compare the distance between paired encoded
  observations (blue) with the distance between their predicted rollouts
  (orange). After teleportation (gray), observed states separate sharply while
  predicted states remain substantially closer across all three variants.
  Curves show medians and interquartile ranges over the same 16 geometries;
  latent scales differ across models.}
  \label{fig:variant-landscapes-swaps}
\end{figure}

Tables~\ref{tab:variantprobes} and \ref{tab:variantrankplanning} report the
full results for all three variants, with Color included for comparison.
For Shape and Palette, linear probes achieve mean location $R^2$ of $.907$
and $.930$, respectively, compared with only $.203$ and $.258$ for
cue-indexed coordinates; MLP probes show the same gap. Decoder
reconstructions and energy landscapes provide complementary evidence in
Figures~\ref{fig:variant-decoders} and
\ref{fig:variant-landscapes-swaps}. Additional details on the landscape,
cue-swap, and planning protocols are provided in
Appendices~\ref{app:landscapes}, \ref{app:portal-swap}, and
\ref{app:planning}. Together, these results show that the observed behavior is not specific to
the original color cues, but generalizes across multiple forms of visual
cueing.

The variants use separately trained checkpoints from different code revisions,
so these comparisons do not isolate cue appearance as the only change.
Shape location probes were fitted after training to saved frozen features,
using the same ridge procedure and episode splits described in
Appendix~\ref{app:probes}.
 
\begin{table}[!htbp]
\centering
\caption{\textbf{Linear and MLP probes recover locations more accurately than cues.} Entries are linear/MLP MAE (pixels) and $R^2$, averaged over $x/y$; MLP values average three fits. Top/bottom are ordered within each room group; cue rows identify paired endpoints. Both use the same test episodes, with 640/512 fit episodes (Appendix~\ref{app:probes}).}
\label{tab:variantprobes}
\renewcommand{\arraystretch}{1.10}
\setlength{\tabcolsep}{3pt}
\begin{tabular*}{\linewidth}{@{\extracolsep{\fill}}llrrrr@{}}
\toprule
 & & \multicolumn{2}{c}{Central room} & \multicolumn{2}{c}{Destination rooms} \\
\cmidrule(lr){3-4}\cmidrule(l){5-6}
Variant & Endpoint & MAE $\downarrow$ & $R^2\uparrow$ & MAE $\downarrow$ & $R^2\uparrow$ \\
\midrule
Color & Top & \curpred{4.63}{6.14} & \curpred{.919}{.851} & \curpred{2.72}{3.82} & \curpred{.960}{.925} \\
 & Bottom & \curpred{5.14}{6.34} & \curpred{.900}{.844} & \curpred{2.82}{4.06} & \curpred{.958}{.919} \\
\noalign{\vskip 2pt}
\cdashline{2-6}[.5pt/2pt]
\noalign{\vskip 2pt}
 & Green & \curpred{25.05}{25.43} & \curpred{.256}{.275} & \curpred{29.81}{29.47} & \curpred{.180}{.257} \\
 & Orange & \curpred{25.01}{25.40} & \curpred{.289}{.318} & \curpred{29.72}{29.72} & \curpred{.172}{.240} \\
\midrule
Shape & Top & \curpred{5.88}{7.27} & \curpred{.868}{.803} & \curpred{3.19}{4.32} & \curpred{.941}{.905} \\
 & Bottom & \curpred{6.06}{7.28} & \curpred{.872}{.809} & \curpred{3.14}{4.16} & \curpred{.948}{.911} \\
\noalign{\vskip 2pt}
\cdashline{2-6}[.5pt/2pt]
\noalign{\vskip 2pt}
 & Triangle & \curpred{25.18}{25.36} & \curpred{.229}{.284} & \curpred{30.75}{29.91} & \curpred{.144}{.207} \\
 & Diamond & \curpred{25.80}{25.76} & \curpred{.253}{.310} & \curpred{30.47}{29.95} & \curpred{.184}{.241} \\
\midrule
Palette & Top & \curpred{4.79}{6.56} & \curpred{.913}{.830} & \curpred{2.63}{3.68} & \curpred{.962}{.929} \\
 & Bottom & \curpred{5.34}{7.00} & \curpred{.893}{.821} & \curpred{2.96}{4.04} & \curpred{.952}{.915} \\
\noalign{\vskip 2pt}
\cdashline{2-6}[.5pt/2pt]
\noalign{\vskip 2pt}
 & Green & \curpred{24.93}{25.80} & \curpred{.262}{.265} & \curpred{29.06}{30.00} & \curpred{.217}{.211} \\
 & Blue & \curpred{24.95}{25.89} & \curpred{.315}{.303} & \curpred{28.88}{29.44} & \curpred{.239}{.257} \\
\bottomrule
\end{tabular*}
\end{table}

\begin{table}[!htbp]
\centering
\caption{\textbf{Planning success separates more clearly by rank than by cue.}
Entries show CEM/GD task success (\%). Cue 1/Cue 2 denote green/orange (Color),
triangle/diamond (Shape), and green/blue (Palette).
R1/R2 have 25 cases each; Cue 1/Cue 2 have 16/34 cases, pooling both ranks.
Appendix~\ref{app:planning} gives the full cue-by-rank breakdown.}
\label{tab:variantrankplanning}
\renewcommand{\arraystretch}{1.12}
\begin{tabular*}{\linewidth}{@{\extracolsep{\fill}}lcccc@{}}
\toprule
Variant & \multicolumn{2}{c}{Rank-based performance $\uparrow$} & \multicolumn{2}{c}{Cue-based performance $\uparrow$} \\
\cmidrule(lr){2-3}\cmidrule(l){4-5}
 & R1 & R2 & Cue 1 & Cue 2 \\
\midrule
Color & 80/64 & 16/52 & 56.3/62.5 & 44.1/55.9 \\
Shape & 88/76 & 24/40 & 68.8/56.3 & 50.0/58.8 \\
Palette & 80/84 & 28/32 & 56.3/75.0 & 52.9/50.0 \\
\bottomrule
\end{tabular*}
\end{table}

\FloatBarrier

\section{Inverse dynamics modeling loss}
\label{app:ablations}

We add inverse dynamics to improve agent localization and planning, while
leaving cue binding unsupervised.

\subsection{Predictive and inverse-dynamics objectives}

Our implementation builds on Stable WorldModel \citep{maes2026stableworldmodel}.
We train randomly initialized ViT-tiny models on 10,000 successful
trajectories for ten epochs, with batch size 128 and seed 3072. For a
192-dimensional projected state $z_t$ and its prediction $\hat z_{t+1}$,
\[
\mathcal L=\mathcal L_{\mathrm{pred}}+.09\mathcal L_{\mathrm{SIGReg}}
+\lambda_{\mathrm{IDM}}\mathcal L_{\mathrm{IDM}},\qquad
\mathcal L_{\mathrm{pred}}=\frac{1}{192}\mathbb E\|\hat z_{t+1}-z_{t+1}\|_2^2,
\]
\[
\mathcal L_{\mathrm{IDM}}=\frac{1}{10}\mathbb E\|h([z_{t+1},z_t])-a_t\|_2^2.
\]
SIGReg encourages isotropic Gaussian states. The target $a_t$ contains five
normalized 2-D actions. The training-only inverse head is
Linear$(384,512)$, LayerNorm, GELU, and Linear$(512,10)$; its gradients pass
through both states. We use $\lambda_{\mathrm{IDM}}=3.125$.

\subsection{Agent localization and planning}

Adding IDM improves agent-position probes (Table~\ref{tab:agentidm}) and
planning (Table~\ref{tab:idmplanning}). With spatial aggregation, pooled
CEM/GD success rises from 8/8\% to 48/58\%; with CLS, it rises from 4/8\%
to 38/40\%. Within each readout, initialization, training budget, and
evaluation are matched, and only the IDM weight changes.

\begin{table}[!htbp]
\centering
\caption{\textbf{IDM makes the agent's position more accessible.}
Linear probes of agent coordinates on the same four Color checkpoints as
Table~\ref{tab:idmplanning}. Current and predicted states target the current
and next agent position, respectively; MAE is in pixels and $R^2$ averages
$x/y$ scores. Probes fit on 640 episodes and evaluate on 256 disjoint episodes.}
\label{tab:agentidm}
\renewcommand{\arraystretch}{1.12}
\begin{tabular*}{\linewidth}{@{\extracolsep{\fill}}llrrrr@{}}
\toprule
Readout & IDM weight & \multicolumn{2}{c}{Current state} & \multicolumn{2}{c}{Predicted state} \\
\cmidrule(lr){3-4}\cmidrule(l){5-6}
 & & MAE $\downarrow$ & $R^2\uparrow$ & MAE $\downarrow$ & $R^2\uparrow$ \\
\midrule
CLS & 0 & 44.68 & -.068 & 46.11 & -.077 \\
CLS & 3.125 & 16.78 & .703 & 26.21 & .493 \\
Spatial $8\times8$ & 0 & 45.70 & -.189 & 44.77 & -.103 \\
Spatial $8\times8$ & 3.125 & 20.87 & .680 & 25.28 & .537 \\
\bottomrule
\end{tabular*}
\end{table}

\begin{table}[!htbp]
\centering
\caption{\textbf{IDM improves planning with either readout.}
Color task success (\%); every cell reports CEM/GD. R1/R2 have 25 cases
each; Cue 1 (green) and Cue 2 (orange) have 16/34 cases, pooling ranks.
Within each readout, the IDM pair shares initialization, training budget,
and evaluation settings.}
\label{tab:idmplanning}
\renewcommand{\arraystretch}{1.12}
\setlength{\tabcolsep}{3pt}
\begin{tabular*}{\linewidth}{@{\extracolsep{\fill}}llcccc@{}}
\toprule
Readout & IDM weight & \multicolumn{2}{c}{Rank-based performance $\uparrow$} & \multicolumn{2}{c}{Cue-based performance $\uparrow$} \\
\cmidrule(lr){3-4}\cmidrule(l){5-6}
 & & R1 & R2 & Cue 1 & Cue 2 \\
\midrule
CLS & 0 & 8/12 & 0/4 & 12.5/12.5 & 0.0/5.9 \\
CLS & 3.125 & 68/52 & 8/28 & 50.0/50.0 & 32.4/35.3 \\
Spatial $8\times8$ & 0 & 12/12 & 4/4 & 12.5/6.3 & 5.9/8.8 \\
Spatial $8\times8$ & 3.125 & 80/64 & 16/52 & 56.3/62.5 & 44.1/55.9 \\
\bottomrule
\end{tabular*}
\end{table}

\FloatBarrier
\section{Spatial aggregation}
\label{app:aggregator}

Replacing CLS with spatial aggregation improves tunnel localization under
both objectives (Table~\ref{tab:readoutcontrols}). With IDM, tunnel MAE
falls from 7.42 to 3.83 pixels and $R^2$ rises from .684 to .934. This gain
concerns tunnel positions: agent-position probes are stronger with CLS+IDM
(Table~\ref{tab:agentidm}).

\begin{table}[ht]
\centering
\caption{\textbf{Spatial aggregation improves tunnel localization at either IDM weight.}
Current projected states from the same four epoch-10 Color checkpoints as
Tables~\ref{tab:agentidm} and \ref{tab:idmplanning}, all trained with the same
implementation and seed 3072. MAE and $R^2$ use the same four tunnel endpoints,
indexed by cue or position; agent coordinates are evaluated separately.
Encoder initialization differs between readouts.}
\label{tab:readoutcontrols}
\renewcommand{\arraystretch}{1.12}
\begin{tabular*}{\linewidth}{@{\extracolsep{\fill}}llrrrr@{}}
\toprule
Readout & IDM weight & Cue MAE $\downarrow$ & Cue $R^2\uparrow$ & Tunnel MAE $\downarrow$ & Tunnel $R^2\uparrow$ \\
\midrule
CLS & 0 & 31.16 & -.007 & 17.51 & -.020 \\
CLS & 3.125 & 27.44 & .307 & 7.42 & .684 \\
Spatial $8\!\times\!8$ & 0 & 28.40 & .162 & 5.03 & .898 \\
Spatial $8\!\times\!8$ & 3.125 & 27.40 & .224 & 3.83 & .934 \\
\bottomrule
\end{tabular*}
\end{table}

\begin{figure}[!t]
\centering
\includegraphics[width=\linewidth,height=.78\textheight,keepaspectratio]{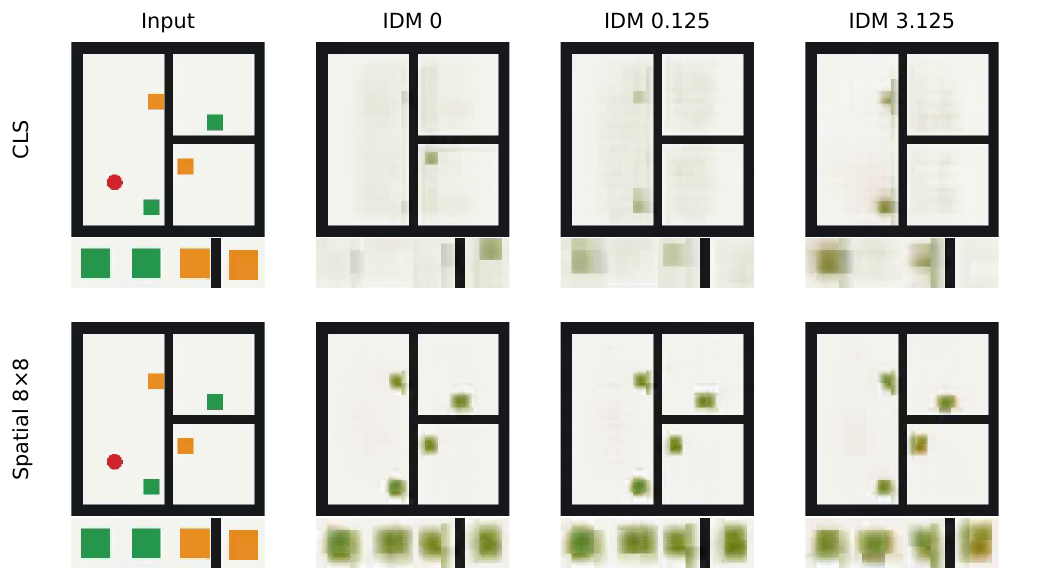}
\caption{\textbf{IDM and spatial readout change reconstructions while cue distinctions remain weak.}
Training snapshots for three IDM weights (0, .125, and 3.125) from a Color
decoder sweep are shown with both CLS and spatial $8\times8$ readouts, giving six conditions for the same input
(frame 0, first clip). Strips enlarge the green hub, green leaf, orange hub, and orange leaf
cues, from left to right, without altering their pixels. Final-checkpoint probe results are reported in Table~\ref{tab:readoutcontrols}.
The zero-weight condition retains an allocated IDM head; CLS
denotes the native readout.}
\label{fig:idmreadoutdecoder}
\end{figure}

\subsection{Spatial readout}
Inspired by the learned feature aggregation of Temporal Straightening
\citep{wang2026temporal}, we replace the CLS readout with a spatial readout
that adaptively average-pools patch tokens to an $8\times8$ grid. The pooled
tokens are flattened, normalized with LayerNorm, and linearly projected to a
192-dimensional feature. Both CLS and spatial readouts then use LeWM's
$\mathrm{Linear}(192,2048)$--BatchNorm--GELU--$\mathrm{Linear}(2048,192)$
projector, with current-state probes applied to its output.
Figure~\ref{fig:idmreadoutdecoder} compares the resulting reconstructions
across readouts and IDM weights. Spatial aggregation makes tunnel locations
substantially more visible, while cue distinctions remain weak.

\subsection{Why we use IDM and spatial aggregation}
We use IDM and spatial aggregation to separate weak cue binding from broader
representational failure. IDM improves agent localization and planning, while
spatial aggregation improves tunnel localization. With these adaptations,
LeWM reliably captures the agent and tunnel geometry, yet cue recovery remains
weak. The same location--cue gap persists with CLS+IDM and with spatial
aggregation without IDM; only removing both substantially degrades location
recovery as well (Table~\ref{tab:readoutcontrols}). Thus, the cue-binding gap
cannot be explained solely by poor spatial representations.

We further replicate the CLS analysis across all three Tunnel Room variants
below. Cue-swap rollouts use the primary spatial+IDM models.

\FloatBarrier

\subsection{CLS replication across variants}
\label{app:clsreplication}

\begin{figure}[ht]
\centering
\includegraphics[width=\linewidth]{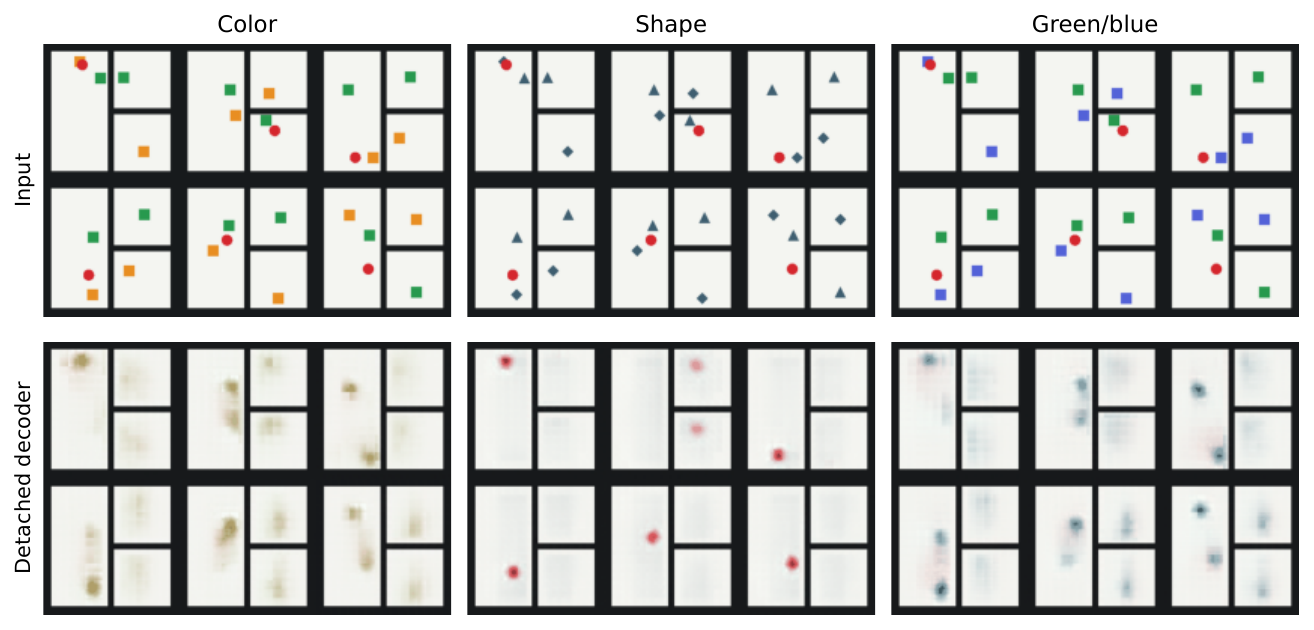}
\caption{\textbf{Cue distinctions weaken in the matched CLS reconstructions.}
Inputs (top) and decoder outputs (bottom) for Color, Shape, and green/blue
with IDM 3.125, from Table~\ref{tab:matchedidm}. Each column shows frame 2
of all six logged epoch-10 validation clips.}
\label{fig:clscontroldecoders}
\end{figure}

To test whether the location--cue gap depends on spatial aggregation, we train
six additional CLS-based models across Color, Shape, and Palette, with and
without IDM (Table~\ref{tab:matchedidm}). All six models share one
implementation; their implementation and checkpoints differ from the readout controls in
Table~\ref{tab:readoutcontrols}. With IDM, location $R^2$ exceeds cue $R^2$
across all three variants, reproducing the main qualitative result without
spatial aggregation. Without IDM, both location and cue $R^2$ become negative,
indicating a broader failure to recover spatial structure. Detached
reconstructions show a similar pattern, with tunnel markers remaining faint
or poorly distinguished (Figure~\ref{fig:clscontroldecoders}).

\begin{table}[ht]
\centering
\caption{\textbf{A separate CLS replication across three cue renderings.}
Current projected states at epoch 10. All six runs share one
training implementation and the same four-endpoint ridge protocol. These
are separate checkpoints from Table~\ref{tab:readoutcontrols}; each IDM pair
shares initialization of common modules.}
\label{tab:matchedidm}
\renewcommand{\arraystretch}{1.12}
\setlength{\tabcolsep}{3pt}
\begin{tabular*}{\linewidth}{@{\extracolsep{\fill}}lllrrrr@{}}
\toprule
Variant & Readout & IDM & Cue MAE $\downarrow$ & Cue $R^2\uparrow$ & Tunnel MAE $\downarrow$ & Tunnel $R^2\uparrow$ \\
\midrule
Color & CLS & 0 & 31.48 & -.035 & 17.65 & -.039 \\
Color & CLS & 3.125 & 28.18 & .264 & 8.16 & .653 \\
Shape & CLS & 0 & 31.54 & -.006 & 17.55 & -.009 \\
Shape & CLS & 3.125 & 29.53 & .140 & 12.26 & .392 \\
Green/blue & CLS & 0 & 31.81 & -.041 & 17.57 & -.035 \\
Green/blue & CLS & 3.125 & 28.01 & .262 & 8.10 & .661 \\
\bottomrule
\end{tabular*}
\end{table}

\section{Experimental protocols}
\label{app:protocols}

\subsection{Trajectory collection}
\label{app:collection}

The corpus contains 10,000 successful episodes (651,357 stored steps),
selected from paired hidden/visible scenarios solved within 500 steps.
Each scenario randomizes tunnel positions and cue pairing, agent start,
target leaf, and target position. A cue-aware scripted policy approaches
the correct entrance with Gaussian action noise (standard deviation 2),
a .05 probability of repeating the previous action, and componentwise
clipping to $[-1,1]$. Agent speed is 5 pixels per step. Shape and Palette
redraw the same trajectories without changing geometry, actions, or goals.
Training uses four-frame clips at stride five; each latent transition
receives all five intervening 2-D actions as a 10-D block.

\subsection{Probes}
\label{app:probes}

\begin{figure}[h]
  \centering
  \includegraphics[width=.80\linewidth]{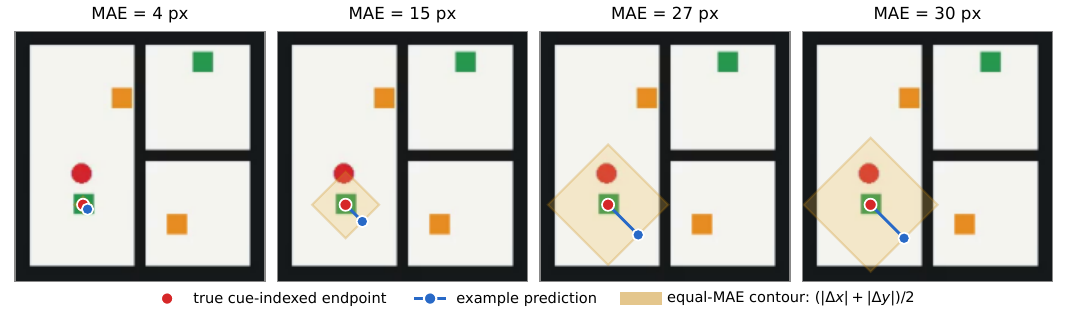}
  \caption{\textbf{Coordinate error at the task scale.} The gold contour
  marks predictions with a fixed per-coordinate MAE; the blue point is one
  illustrative prediction. From left to right, the panels show 4 px
  (approximately the spatial Color location error), 15 px (a coarse-error
  example), 27 px (approximately the cue-coordinate error), and 30 px
  (an illustrative constant-baseline error). The task-specific constant baseline and
  $R^2$, not a universal pixel threshold, determine the interpretation.}
  \label{fig:mae}
\end{figure}

Linear probes standardize features and fit ridge regression ($\alpha=10$)
on 640 episodes, then evaluate on 256 disjoint episodes. These episodes
belong to the world-model training corpus: the probes measure frozen-feature
accessibility, not generalization to unseen training episodes. MAE and $R^2$
are averaged over endpoint coordinates; the Color constant-predictor MAE is
31.19 pixels. Figure~\ref{fig:mae} illustrates the coordinate-error scale.

LeWM's original study uses nonlinear probes to assess physical quantities
\citep{maes2026leworldmodel}. Our MLP has two 256-unit ReLU hidden layers
and predicts 16 coordinates for four position-indexed and four cue-indexed
endpoints. We use 512 fit, 128 validation, and 256 test episodes, with
normalization fitted only on the fit split. AdamW trains full batches for
up to 1,000 epochs with patience 100. Validation MSE selects the learning
rate ($10^{-3}$ or $3\times10^{-4}$), weight decay (0 or .01), and stopping
epoch. Tables~\ref{tab:probes} and \ref{tab:variantprobes} average three MLP
initializations and compare them with linear probes fitted on 640 episodes;
both use the same 256 test episodes.

\subsection{Rank-based planning protocol}
\label{app:planning}

For each episode, we sample a geometry, cue pairing, valid hub start, and
goal position in a leaf room. Unlike evaluations that select a future state
from the same trajectory (e.g., a fixed temporal offset) as the goal, we
sample the goal position independently. The planner must therefore infer
which tunnel leads to the goal. We classify episodes by \emph{rank}: in R1, the entrance nearest
the agent leads to the goal room; in R2, the farther entrance does.
Our evaluation criteria contain 25 oracle-solvable cases of each rank.
An episode succeeds if the agent comes within 16 pixels of the goal within
400 primitive steps; timeouts are failures.

Both planners minimize the squared distance between the predicted terminal
representation and the goal representation. Each planning horizon comprises
five latent steps of five primitive actions each, with all 25 actions executed
before replanning. CEM optimizes 300 candidate sequences using 30 elites for
30 iterations, initialized from a unit-variance Gaussian with its mean included.
GD optimizes 100 sequences for 30 AdamW steps at learning rate $.1$, using one
zero initialization and 99 Gaussian initializations. Both planners use seed
3072; actions are inverse-standardized and clipped to the environment bounds.

Probes, planning experiments, and energy landscapes all use the same epoch-10
spatial+IDM checkpoints.

Cue groups are defined by the tunnel required to reach the goal, rather than
the tunnel selected by the planner. Because these groups contain different
rank distributions, we report cue-by-rank results separately in
Table~\ref{tab:cuebyrank}: Green/Triangle contains 12 R1 and 4 R2 episodes,
whereas Orange/Blue/Diamond contains 13 R1 and 21 R2 episodes.

Table~\ref{tab:firstentrance} separately reports the first tunnel entered,
including episodes in which no tunnel is reached. First entrance and final
success measure different behaviors: entering the correct leaf does not
guarantee reaching the goal, and a planner may recover after initially
entering the wrong tunnel. We do not include a random-policy success baseline.
\begin{table}[!htbp]
\centering
\caption{\textbf{Success falls on the farther entrance for both cue identities.}
Task success (\%) by the cue required to reach the goal room.
$n_1/n_2$ gives R1/R2 case counts; All pools both ranks.
Cue groups have unequal rank support, including only four R2 cases for
Green/Triangle.}
\label{tab:cuebyrank}
\renewcommand{\arraystretch}{1.08}
\setlength{\tabcolsep}{3pt}
\begin{tabular*}{\linewidth}{@{\extracolsep{\fill}}llrrrrrrr@{}}
\toprule
Variant & Required cue & $n_1/n_2$ & \multicolumn{3}{c}{CEM success $\uparrow$} & \multicolumn{3}{c}{GD success $\uparrow$} \\
\cmidrule(lr){4-6}\cmidrule(l){7-9}
 & & & All & R1 & R2 & All & R1 & R2 \\
\midrule
Color & Green & 12/4 & 56.3 & 75.0 & 0.0 & 62.5 & 66.7 & 50.0 \\
 & Orange & 13/21 & 44.1 & 84.6 & 19.0 & 55.9 & 61.5 & 52.4 \\
\addlinespace[2pt]
Shape & Triangle & 12/4 & 68.8 & 91.7 & 0.0 & 56.3 & 66.7 & 25.0 \\
 & Diamond & 13/21 & 50.0 & 84.6 & 28.6 & 58.8 & 84.6 & 42.9 \\
\addlinespace[2pt]
Palette & Green & 12/4 & 56.3 & 75.0 & 0.0 & 75.0 & 91.7 & 25.0 \\
 & Blue & 13/21 & 52.9 & 84.6 & 33.3 & 50.0 & 76.9 & 33.3 \\
\bottomrule
\end{tabular*}
\end{table}

\begin{table}[!htbp]
\centering
\caption{\textbf{The nearer, wrong entrance is often chosen first on R2.}
Counts out of 25 episodes per row. Columns are mutually exclusive and
include every episode. These are actual teleport events, not visits near
a portal.}
\label{tab:firstentrance}
\begin{tabular*}{\linewidth}{@{\extracolsep{\fill}}llrrr@{}}
\toprule
Variant & Planner & Nearer (wrong) & Farther (correct) & No entry \\
\midrule
Color & CEM & 22 & 1 & 2 \\
 & GD & 13 & 12 & 0 \\
Shape & CEM & 19 & 5 & 1 \\
 & GD & 14 & 9 & 2 \\
Palette & CEM & 18 & 7 & 0 \\
 & GD & 18 & 7 & 0 \\
\bottomrule
\end{tabular*}
\end{table}

\section{Energy-map construction}
\label{app:landscapes}

We fix one layout and place the agent at the 210 valid centers of a
$20\times20$ image grid, holding tunnel positions and cues unchanged.
For each goal image, the learned energy $E$ is the squared distance between
the frozen projected features of the current observation and the goal.
The geodesic reference energy is the shortest remaining walking distance
through the true paired tunnels, computed on a navigation graph that follows
the environment's portal-entry and re-entry rules; teleportation adds no
walking distance. We evaluate both maps at the same positions and interpolate
within each room for display. Yellow indicates low energy, with a shared
scale across the two goals in each column. Learned energy uses squared
feature units; the reference uses pixels. These maps compare observed states;
the planner applies the learned energy to predicted states. 

\FloatBarrier
\section{Transition-diversity ablation}
\label{app:exposure}
Cue-dependent crossings make up only 1.90\% of raw transitions and touch
8.95\% of training target intervals. We therefore test whether greater
crossing exposure helps. We identify tunnel crossings in the recorded
Color trajectories and retain every valid 20-step window with exactly one
crossing in its first 15 actions. The model sees four observations at
steps 0, 5, 10, and 15, so each added clip contains three prediction
intervals, exactly one of which crosses a tunnel. These clips reuse the
original observations and actions; they do not introduce new trajectories.

Every epoch retains all 416,730 ordinary training windows. We then add
approximately 10\%, 50\%, or 100\% as many crossing clips from the training
split, with a small adjustment to fill complete batches. We balance the
added clips across the three possible crossing intervals and shuffle them
with the ordinary windows. This balance holds over the epoch, not within
every minibatch. When a crossing-interval pool is exhausted, we reshuffle
it and draw from it again. Validation remains the original unmodified
10\% split.

The added ratio is relative to the ordinary windows, so a 100\% addition
makes crossing clips half of the final epoch (Table~\ref{tab:exposuremix}).
Only one of each clip's three prediction intervals crosses a tunnel.
These added clips therefore contribute about 16.7\% crossing targets at
this ratio. Including the crossings already present in the ordinary
windows brings the estimated total to 21.1\%, using the corpus rate of
8.95\% for the ordinary windows.

\begin{table}[!htbp]
\centering
\caption{\textbf{Extra crossing clips increase exposure and training cost.}
Ratios and epoch sizes are approximate because added counts are adjusted
for complete batches. The added-clip share counts only the extra draws;
ordinary windows also contain naturally occurring crossings.}
\label{tab:exposuremix}
\begin{tabular}{@{}rrr@{}}
\toprule
Added clips / ordinary windows & Added share of final epoch & Relative epoch size \\
\midrule
0\% & 0\% & $1.00\times$ \\
10\% & 9.1\% & $1.10\times$ \\
50\% & 33.3\% & $1.50\times$ \\
100\% & 50.0\% & $2.00\times$ \\
\bottomrule
\end{tabular}
\end{table}

\begin{figure}[ht]
  \centering
  \includegraphics[width=\linewidth]{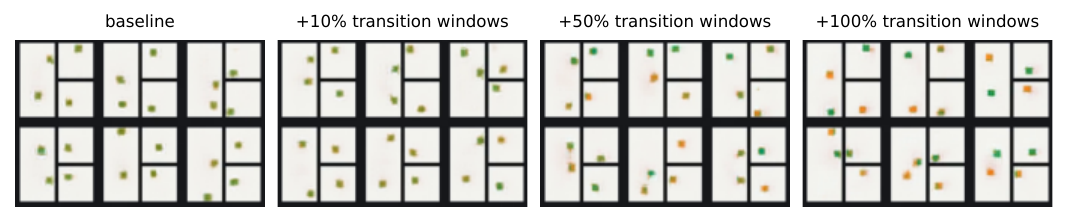}
  \caption{\textbf{Transition-focused sampling changes decoder appearance.}
  Selected reconstructions appear more saturated, but frames differ across
  conditions and cue identity is not measured. Coordinate $R^2$ does not
  improve consistently; added windows increase compute.}
  \label{fig:diversity}
\end{figure}

Reconstructions appear more saturated (Figure~\ref{fig:diversity}), but cue
$R^2$ changes from .224 to .222/.174/.200 and MAE remains 27.2--28.1 pixels.
Frames differ and the extra windows also increase compute, so the result
is inconclusive; a matched-budget comparison is needed.

\FloatBarrier

\section{Controlled portal swaps and predicted crossings}
\label{app:portal-swap}

We swap the two hub cues while fixing tunnel positions and leaf cues,
thereby changing destinations without moving entrances. Across 16 geometries
(eight per rank), paired worlds receive the same 80 actions: ten waiting
steps, an approach to the nearer entrance, then zero actions. Crossing
occurs at steps 15--25. Geometry and actions are shared across variants.
Figure~\ref{fig:color-swap}a uses a separate illustration excluded from these
statistics.

Rollouts are conditioned on observations at steps 0, 5, and 10, then use
only predicted history and five-action blocks. We separately encode the
actual trajectories. Figure~\ref{fig:color-swap}b aligns the first sampled
post-crossing frame to zero; its preceding five-step interval contains the
crossing. Every point uses the same 16 cases. At $-15/-10/-5$, only 0/4/12
rollout values are forecasts; the rest are conditioning observations. All
values from zero onward are forecasts. Table~\ref{tab:swap} summarizes the
first three post-crossing samples. General forecast
error remains an alternative explanation for attenuated separation.

\begin{table}[!htbp]
\centering
\caption{\textbf{Predictions understate the consequences of a cue swap.}
The forecast ratio compares
mean predicted and observed separation over the first three post-crossing
samples. Entries show medians [25th, 75th percentiles] across 16 geometries,
not confidence intervals.}
\label{tab:swap}
\renewcommand{\arraystretch}{1.12}
\setlength{\tabcolsep}{4pt}
\begin{tabular}{@{}lr@{}}
\toprule
Variant & Forecast / observed \\
\midrule
Color & 0.25 [0.17, 0.31] \\
Shape & 0.42 [0.30, 0.46] \\
Palette & 0.18 [0.15, 0.26] \\
\bottomrule
\end{tabular}
\end{table}

\FloatBarrier
\section{Related work}
\label{app:related}

Feature-based world models span photometric prediction in Image World
Models \citep{garrido2024iwm}, planning with pretrained DINOv2 patch features
\citep{zhou2025dinowm,oquab2023dinov2}, and end-to-end latent dynamics in
PLDM and LeWM \citep{sobal2025latentplanning,maes2026leworldmodel}. Tunnel
Room tests whether the features used for prediction retain small cues that
change the destination of an action.

Representation objectives offer different inductive biases: VCReg and its variants,
including Radial-VCReg, regularize feature statistics
\citep{bardes2022vicreg,kuang2026radialvcreg}, LeJEPA uses Gaussian
regularization \citep{balestriero2025lejepa}, and Rectified LpJEPA encourages
sparse nonnegative features \citep{kuang2026rectified}. LeJEPA identifiability
results assume particular latent distributions and dynamics
\citep{klindt2026when}; those assumptions are not established here.
Slow-feature experiments and deep-linear analyses show preferences for
predictable features \citep{sobal2022slow,littwin2024jepa}, but do not explain
our cue-binding gap, since the cues themselves persist.

Potential remedies include inverse-dynamics and auxiliary objectives
\citep{ivashkov2026sensorimotor,yu2025auxjepa}, value-guided planning
\citep{destrade2025value}, and physical-state grounding
\citep{yan2026psgjepa}. Temporal Straightening studies latent geometry for
planning \citep{wang2026temporal} and inspires our spatial readout. Our
ablations motivate that readout and IDM while leaving the mechanism of
weak cue binding unresolved.

\end{document}